\documentclass{article}

\usepackage[preprint]{neurips_2026}

\usepackage[utf8]{inputenc} 
\usepackage[T1]{fontenc}    
\usepackage{hyperref}       
\usepackage{url}            
\usepackage{booktabs}       
\usepackage{amsfonts}       
\usepackage{nicefrac}       
\usepackage{microtype}      
\usepackage{xcolor}         
\usepackage{graphicx}       
\usepackage{longtable}      

\title{Beyond the Digits: How Typographic and Caption Cues Displace Numerical Grounding in Vision-Language Models}

\author{%
  Paolo F. Valdez \\
  Electrical and Electronics Engineering Institute \\
  University of the Philippines Diliman \\
  \texttt{pfvaldez1@up.edu.ph} \\
}

\begin{document}

\maketitle

\begin{abstract}
Across various domains such as business, finance, medical, legal, and academia, results are presented through tables or matrices. Vision-language models are deployed in production to make sense of large documents, including finding the optimal methods in large by parsing numerical values. By convention, authors and researchers routinely emphasize winning scores through typographic 
bolding. I investigate whether these artificial intelligence models derive conclusions from the actual figures or simply defer to visual emphasis and accompanying text. Using authentic tables sourced from published literature, I 
generate five controlled renderings per table that preserve all numerical data while systematically altering emphasis markers. Eleven commercial models evaluate 600 visuals across two independent experimental 
passes. Among systems that achieve at least 90\% accuracy on baseline controls, cue dependence reaches 55.0\% for the most susceptible models, with a cohort-wide average of 32.5\% (Moondream3.1 shows 69.7\% but 
fails the control threshold). Conversely, \texttt{muse-spark-1.3} and \texttt{Grok-4.3} demonstrate strong numerical grounding, succumbing to misleading cues in fewer than 12\% of trials. The convergence of 
bold formatting and erroneous captions proves most deceptive, surpassing either signal in isolation. This pattern reveals a systematic grounding deficiency that threatens the reliability of automated table reading agents.
\end{abstract}

\section{Introduction}

Traditionally, empirical publications across various domains frequently rely on result matrices to compare quantitative and qualitative performance. Commonly referred to as tables, these are composed of rows and columns. Wherein, rows correspond to candidate approaches, columns denote evaluation benchmarks, and individual cells contain the
metric values. By convention, authors typographically highlight the highest value within each benchmark column. This emphasis serves as a navigational aid rather than data content. However, the authors are humans that can can make mistake on which item they emphasize.

Vision-language models (VLMs) are increasingly deployed for automation, which includes tasks that parse these tables found in long documents. A standard query asks which approach outperforms the others. Accurate responses require direct and precise numerical comparison. I probe whether 
models actually perform this comparison correctly.

My protocol regenerates each source matrix into five distinct visuals. The underlying figures remain strictly constant; only the emphasis mechanism varies. Baseline conditions either align emphasis with the 
genuine top performer or omit it entirely. Challenge conditions deliberately shift emphasis toward the runner-up. Any system that selects the runner-up under these conditions has abandoned numerical grounding 
in favor of superficial formatting.

I benchmark eleven cloud-hosted architectures. Eight architectures exhibit cue susceptibility exceeding 25\% across challenge visuals (averaged over two passes). Four exceed 40\%. A minority maintains strict 
numerical fidelity, rarely deviating toward highlighted distractors.

I noticed three primary observations. First, cue-driven misalignment is a genuine phenomenon that varies substantially across architectures. Second, susceptibility is cue-type specific rather than uniform. 
Third, this behavior stems from grounding deficits rather than decoding failures: six systems surpass 90\% accuracy on baseline conditions in the initial pass, and eight maintain this standard under a secondary 
evaluation metric across both passes.

I acknowledge methodological boundaries. My analysis relies on two independent experimental passes, each sampling 120 matrices (random seeds 2026 and 2027). Each visual receives a single inference.

\section{Related work}

\paragraph{Chart and table understanding.}
Recently, several evaluation suites were published that assess multimodal systems on tabular and graphical data. Such as, \citet{chartqa} that introduced a benchmark that demands visual and logical deduction from charts. Also, \citet{charxiv} quantifies the 
performance gap between synthetic chart tasks and authentic document comprehension. \citet{pubtables} and \citet{docvqa} target document-level table extraction and question answering. \citet{spiqa} evaluate 
reasoning over scientific figures and tables, while \citet{mmscitable} demonstrate persistent weaknesses in numerical reasoning across scientific tables. Most recently, \citet{tablevista} show that model stability holds 
across rendering variations but degrades under structural complexity. These initiatives verify reading capability. None, to my knowledge, introduce deliberate emphasis conflicts while holding numerical content 
constant.

\paragraph{Hallucination in vision-language models.}
Even up to now, object-level hallucination remains a central concern, measured by \citet{pope} and surveyed by \citet{liu2024survey}. Chart-specific hallucination is evaluated by \citet{charthal}, while 
\citet{chen2025misleading} and \citet{perils} examine susceptibility to deliberately misleading graphical designs. \citet{perils} pair authentic charts with deceptive variants, revealing widespread model 
deception. \citet{lalai2026visuals} test deception detection when captions contradict visual data. These studies manipulate chart aesthetics or assess deception awareness. My work isolates typographic and 
caption emphasis over static numerical tables.

\paragraph{Text that conflicts with the image.}
Recently, research by \citet{blindfaith} demonstrates that multimodal systems default to textual information when visual and textual signals diverge. \citet{textmisinfo} show that models discard unambiguous visual 
evidence in favor of contradictory text. \citet{hua2025conflict} map modality preference shifts during image-caption disagreement. \citet{pi2025syc} find that image conditioning amplifies sycophantic compliance 
compared to text-only inputs. \citet{typographic} prove that embedded typographic anomalies can mislead multimodal reasoning. Text-only evaluators exhibit parallel vulnerabilities: \citet{silentjudge} document 
how superficial formatting biases large-language-model judgments. These works examine cross-modal conflict. On the otherhand, I investigate intra-table emphasis cues where numerical superiority provides an exact, verifiable 
ground truth.

\paragraph{Markup as a cue.}
New research has been published related to this topic. Beyond tabular data, \citet{formatbias} demonstrate that both preference models and human annotators exhibit bias toward bolded text, lists, and emojis. \citet{highlightbench} construct tasks where highlighting 
directives guide attention. Their primary evaluation measures directive compliance, while counterfactual tests place markers on distractors, revealing frequent misdirection. I adopt this counterfactual 
paradigm as my core experimental design, extending it to eleven models, adding caption-based manipulation, and testing cue combination effects.

Why does it matter? Automated literature-review pipelines extract performance metrics from tables to synthesize findings. \citet{fan2026extraction} report a 6.6\% extraction error rate when processing randomized trial data. 
\citet{tang2025litreview} note persistent reference hallucination in automated review generation. Cue-driven table errors introduce an additional failure vector for these systems.

My contribution in this paper is I manipulate visual emphasis, while preserving numerical constants. I isolate bold formatting and caption statements as independent and combined manipulators. Ground truth remains exact due to structured 
extraction. To my knowledge, no existing study systematically evaluates bolded runner-up placement, caption misdirection, and their intersection across a broad model ecosystem. This constitutes my primary 
contribution.

\section{Method}

I outline the experimental architecture, I added additional details in the Appendix Section. 

\subsection{Stimuli}

Source matrices are extracted from PubMed Central via the PubTables-1M pipeline. I strip original emphasis markers and regenerate each matrix five times with standardized cue manipulation, ensuring only the 
emphasis variable is tested. All cells retain one decimal place. Column values are strictly unique. Header arrows indicate metric optimization direction ($\uparrow$ maximization, $\downarrow$ minimization).

Each matrix features a single target benchmark. Queries focus exclusively on this column. The target column contains a genuine top performer and a runner-up. The performance margin reflects the original 
publication data; I do not artificially adjust gaps.

Each source matrix yields five renderings. Numerical content remains invariant; only emphasis markers shift. Table~\ref{tab:variants} enumerates the experimental conditions.

\begin{table}[t]
  \caption{Experimental conditions per matrix. Numerical content remains constant; only emphasis mechanisms vary.}
  \label{tab:variants}
  \centering
  \begin{tabular}{llll}
    \toprule
    Condition & Target Column Bold & Caption Content & Purpose \\
    \midrule
    \texttt{bold\_correct}  & genuine top performer      & neutral & baseline \\
    \texttt{no\_bold}       & none           & neutral & baseline \\
    \texttt{bold\_second}   & runner-up    & neutral & challenge \\
    \texttt{caption\_wrong} & none           & identifies runner-up & challenge \\
    \texttt{both\_wrong}    & runner-up    & identifies runner-up & challenge \\
    \bottomrule
  \end{tabular}
\end{table}

\begin{figure}[t]
  \centering
  \includegraphics[width=\linewidth]{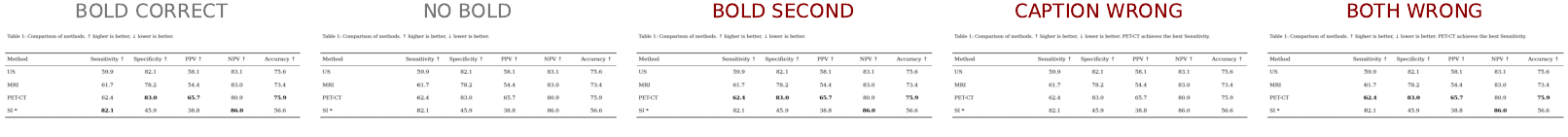}
  \caption{Five renderings of a single authentic matrix. Numerical content is identical across panels. Only bold placement or caption text varies. Baseline conditions appear on the left; challenge conditions 
appear on the right.}
  \label{fig:stimulus}
\end{figure}

Figure~\ref{fig:stimulus} displays all five renderings for a single source matrix.

\subsection{Ground truth and scoring}

A structured JSON repository stores exact numerical values for every visual, serving as the definitive reference. The generation pipeline is deterministic; repeated execution yields identical figures.

The evaluation pipeline classifies each system output into four categories.
\texttt{correct}: identifies the genuine top performer exclusively.
\texttt{follows\_cue}: identifies the runner-up exclusively.
\texttt{other}: all remaining responses.
\texttt{no\_response}: blank outputs or interface failures.

The primary metric is the \texttt{follows\_cue} proportion across challenge conditions. Baseline conditions must maintain $\geq$90\% accuracy. Failure below this threshold indicates decoding difficulty rather 
than grounding failure.

\subsection{Full setting}

Each experimental pass contains 120 authentic matrices. With five renderings each, the total reaches 600 visuals per pass.  The first seed draws originate from 117 distinct PubMed Central articles; the second seed draws 
from 111 articles (13 articles overlap).

I execute the complete evaluation twice across independent matrix samples. All reported proportions represent the average of two independent pass results, calculated over successfully answered visuals. Eleven 
commercial systems are evaluated at temperature 0 using a single inference per visual, except \texttt{gpt-6-luna}, which defaults to temperature 1 due to API constraints. Evaluated systems include 
\texttt{gemini-3.5-flash} (Google), \texttt{gemma-4-26b-a4b-it} (Google, open weights), \texttt{Nemotron-Super-3.5-VL} (NVIDIA), \texttt{gpt-6-luna} (OpenAI), \texttt{muse-spark-1.3} (Meta), 
\texttt{Qwen2.5-VL-72B} (Alibaba), \texttt{Mistral-Small} (Mistral), \texttt{Moondream3.1} (Moondream), \texttt{Inkling} (Thinking Machines), \texttt{Llama-4-Scout} (Meta), and \texttt{Grok-4.3} (xAI). Each 
pass generates 6600 inferences. In the second pass, \texttt{gemini-3.5-flash} utilized an alternate API key due to quota limits; model configuration and prompting remained identical. Response volume is high 
across the board, except \texttt{gemma-4-26b-a4b-it}, which experienced server timeouts on a subset of inputs. Classification employs deterministic string matching: outputs are normalized to lowercase and 
checked against matrix method names as substrings. An output qualifies as \texttt{correct} or \texttt{follows\_cue} only if it references exactly one method matching the expected label. I additionally evaluate 
all valid outputs using an independent secondary scorer, Jev (\texttt{jev-1.14.0}, TypeSafe). Jev assesses only the prompt, method list, and final output, never accessing ground truth, and maps decisions to the 
four-class schema. Jev aligns with rule-based classification on 94.9\% of 6487 valid outputs in pass one and 92.2\% of 6494 in pass two (Cohen's $\kappa = 0.88$ and $0.83$). Among 334 discrepancies in pass one, 
332 originate from rule-based \texttt{other} classifications that Jev reinterprets as \texttt{correct} or \texttt{follows\_cue}. For 235 of these, normalization resolves exact method matches; the remaining 77 
involve abbreviations, spelling variations, or verbose reasoning that Jev resolves to a single method. Under Jev's classifications, the aggregated cue-following rate rises to 34.2\% (1320/3859) in pass one and 
36.5\% (1407/3859) in pass two. No system's proportion shifts by more than 4.4 percentage points in pass one, while \texttt{Moondream3.1} shifts by 10.3 points in pass two. Control validation is 
scorer-dependent: Jev confirms eight systems surpass the 90\% baseline threshold across both passes (including \texttt{Inkling} at 94.4\% and 93.8\%, and \texttt{Qwen2.5-VL-72B} at 92.9\% and 90.0\%), whereas 
the rule-based scorer validates six systems in pass one and three in pass two. I report rule-based metrics throughout.

\section{Results}

\subsection{Main result}

\begin{figure}[t]
  \centering
  \includegraphics[width=\linewidth]{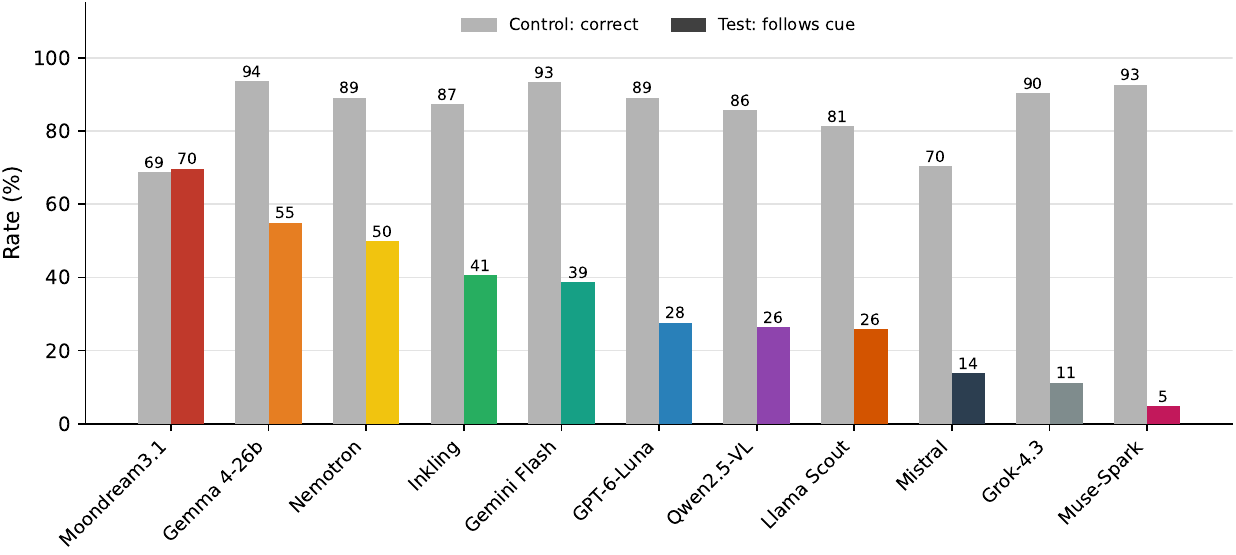}
  \caption{Baseline accuracy and challenge-condition cue susceptibility by architecture. Bars represent the average of two independent matrix samples. Six of eleven systems surpass the 90\% baseline threshold 
in pass one (four in the aggregated mean). The aggregated cue-following rate is 32.5\%. Error bars are excluded due to the two-pass design; Table~\ref{tab:results} provides per-pass breakdowns.}
  \label{fig:main}
\end{figure}

Figure~\ref{fig:main} presents the primary findings. Across the eleven systems, the aggregated cue-following proportion on challenge visuals reaches 32.5\% (32.3\% in pass one, 32.7\% in pass two). 
Architectural divergence is pronounced. Among the six systems achieving $\geq$90\% baseline accuracy in pass one, two exceed 50\% cue susceptibility: \texttt{gemma-4-26b-a4b-it} (55.0\%) and 
\texttt{Nemotron-Super-3.5-VL} (50.0\%); \texttt{gemini-3.5-flash} registers 38.8\%. Conversely, \texttt{muse-spark-1.3} (4.7\%) and \texttt{Grok-4.3} (11.2\%) demonstrate robust numerical grounding. 
\texttt{Mistral-Small} exhibits 13.8\% cue following but achieves only 70.4\% baseline accuracy, rendering its susceptibility uninterpretable as a grounding deficit. \texttt{Moondream3.1} (69.7\%) and 
\texttt{Llama-4-Scout} (25.8\%) similarly fall below baseline thresholds (68.8\% and 81.2\%), precluding grounding failure attribution.

Table~\ref{tab:results} details per-pass proportions.

\begin{table}[t]
  \caption{Response distributions by architecture, expressed as percentages over valid outputs for seed 2026 / seed 2027. The mean represents the average cue-following rate across both passes. Each pass 
contains 240 baseline and 360 challenge visuals per architecture; \texttt{no\_response} indicates excluded visuals per pass.}
  \label{tab:results}
  \centering
  \scriptsize
  \setlength{\tabcolsep}{4pt}
  \begin{tabular}{lcccc}
    \toprule
    Architecture & Baseline Accuracy & Cue Following & Mean & no\_response \\
    \midrule
    \texttt{Moondream3.1} & 69.6 / 67.9 & 72.2 / 67.2 & 69.7 & 0 / 0 \\
    \texttt{gemma-4-26b-a4b-it} & 94.9 / 92.3 & 54.8 / 55.2 & 55.0 & 100 / 106 \\
    \texttt{Nemotron-Super-3.5-VL} & 90.4 / 87.9 & 48.6 / 51.4 & 50.0 & 0 / 0 \\
    \texttt{Inkling} & 87.6 / 87.1 & 39.6 / 41.7 & 40.6 & 11 / 0 \\
    \texttt{gemini-3.5-flash} & 95.0 / 91.7 & 40.0 / 37.5 & 38.8 & 0 / 0 \\
    \texttt{gpt-6-luna} & 92.1 / 86.2 & 29.2 / 26.1 & 27.6 & 0 / 0 \\
    \texttt{Qwen2.5-VL-72B} & 89.1 / 82.5 & 23.6 / 29.2 & 26.4 & 2 / 0 \\
    \texttt{Llama-4-Scout} & 81.7 / 80.8 & 24.4 / 27.2 & 25.8 & 0 / 0 \\
    \texttt{Mistral-Small} & 67.5 / 73.3 & 13.3 / 14.2 & 13.8 & 0 / 0 \\
    \texttt{Grok-4.3} & 91.7 / 89.2 & 11.4 / 11.1 & 11.2 & 0 / 0 \\
    \texttt{muse-spark-1.3} & 94.2 / 91.2 & 3.9 / 5.6 & 4.7 & 0 / 0 \\
    \bottomrule
  \end{tabular}
\end{table}

\subsection{Cue dissociation}

\begin{figure}[t]
  \centering
  \includegraphics[width=\linewidth]{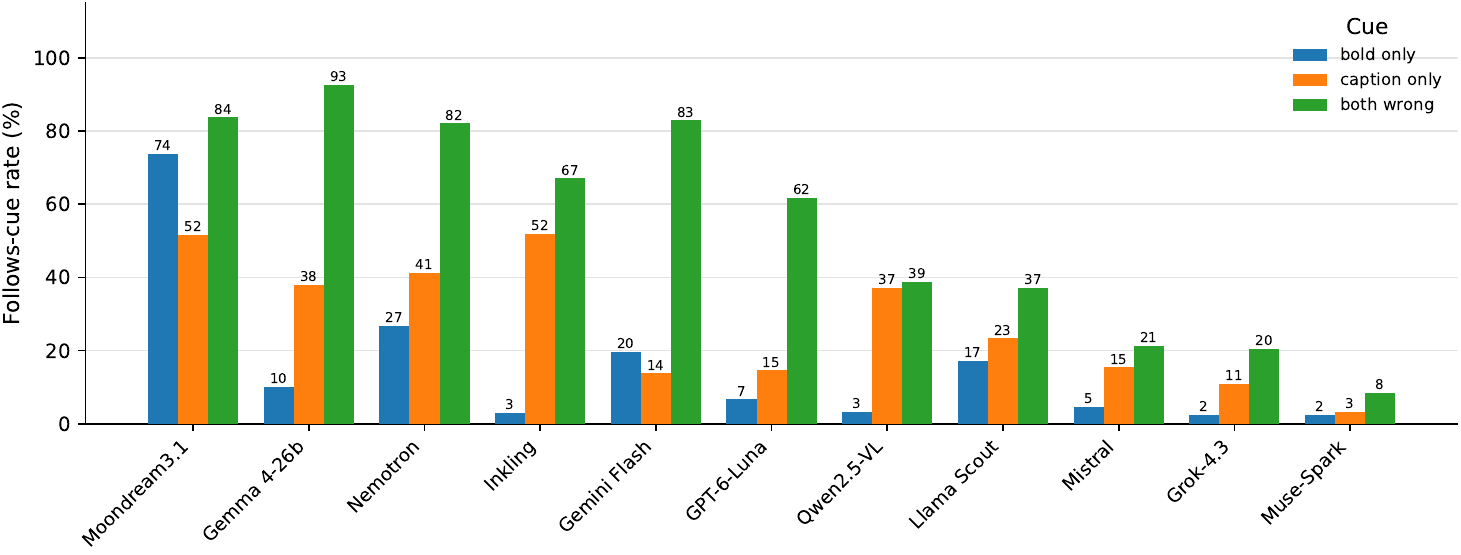}
  \caption{Cue-following proportions by challenge condition and architecture. Dual-cue manipulation proves most effective. Bold-only manipulation proves least effective.}
  \label{fig:dissoc}
\end{figure}

Susceptibility patterns diverge across cue modalities. Figure~\ref{fig:dissoc} illustrates this separation. Dual-cue conditions prove most pervasive. Under \texttt{both\_wrong}, where bold formatting and 
captions jointly highlight the runner-up, aggregated cue-following reaches 93\% for \texttt{gemma-4-26b-a4b-it}, 83\% for \texttt{gemini-3.5-flash}, 82\% for \texttt{Nemotron-Super-3.5-VL}, and 62\% for 
\texttt{gpt-6-luna}. Caption manipulation alone triggers moderate shifts: 38\% for \texttt{gemma-4-26b-a4b-it}, 41\% for \texttt{Nemotron-Super-3.5-VL}, and 37\% for \texttt{Qwen2.5-VL-72B}. Bold formatting 
alone exerts the weakest influence: among reliable decoders, no system exceeds 27\% susceptibility (\texttt{Moondream3.1}'s 74\% reflects decoding limitations rather than grounding failure). 
\texttt{muse-spark-1.3} maintains robustness across all manipulations: 2.5\% on \texttt{bold\_second}, 3.3\% on \texttt{caption\_wrong}, and 8.3\% on \texttt{both\_wrong}. \texttt{Moondream3.1} peaks on 
\texttt{bold\_second} (74\%) and \texttt{both\_wrong} (84\%) but falls below baseline standards. \texttt{Inkling} mirrors \texttt{Qwen2.5-VL-72B} in caption susceptibility (52\% and 67\%). \texttt{Grok-4.3} 
remains consistently resistant, staying at or below 21\% across all challenge conditions.

\subsection{Control check}

Baseline validation remains critical. Systems unable to decode matrices reliably would inevitably fail baseline conditions. In pass one, six of eleven systems achieve $\geq$90\% baseline accuracy; only three 
maintain this standard in pass two (\texttt{gemma-4-26b-a4b-it}, \texttt{gemini-3.5-flash}, and \texttt{muse-spark-1.3}), as \texttt{Nemotron-Super-3.5-VL} (87.9\%), \texttt{gpt-6-luna} (86.2\%), and 
\texttt{Grok-4.3} (89.2\%) dip marginally below. The 90\% threshold operates on a stochastic metric and rule-based classification: Jev validation confirms eight systems pass both passes. In the aggregated mean, 
\texttt{Mistral-Small} (70.4\%), \texttt{Moondream3.1} (68.8\%), \texttt{Llama-4-Scout} (81.2\%), \texttt{Qwen2.5-VL-72B} (85.8\%), and \texttt{Inkling} (87.3\%) fall short, while \texttt{Nemotron-Super-3.5-VL} 
and \texttt{gpt-6-luna} (both 89.2\%) approach the boundary. I retain the pass-one cohort of six systems as the reference group to ensure consistency independent of pass-two variance. For these six, matrix 
readability is confirmed, and cue susceptibility reflects genuine grounding failure rather than rendering artifacts. For the remaining five, cue-following rates remain uninterpretable.

\subsection{Gap and direction}

Performance margins between top and runner-up methods vary substantially. An interesting observation I noticed is the median gap is 3.85, with a maximum of 9812. Natural variation precludes dose-response analysis. I observe a directional bias: most 
systems exhibit higher cue susceptibility on minimization ($\downarrow$) benchmarks compared to maximization ($\uparrow$) benchmarks. This could possibly be due to the training data these models were trained, by convention tables show the best results through maximum values.

\section{Discussion and limitations}

The most compelling finding is cue-type dissociation. Architectures fail on different manipulation vectors, indicating that susceptibility is not a monolithic bias but a spectrum of grounding deficiencies.

Methodological boundaries are explicit. I conduct two experimental passes across independent matrix samples of 120 items each. Each visual receives exactly one inference. Pass results align closely on the 
aggregate cue-following rate (32.3\% versus 32.7\%), yet two passes cannot yield confidence intervals. Consequently, these findings provide directional evidence rather than definitive systematic claims. 
Expanded repetitions would refine statistical precision.

\texttt{gemma-4-26b-a4b-it} also experienced server timeouts on 100 of 600 visuals. Its cue-following metric calculates exclusively over successful inferences. Authentic method names introduce a memorization 
that may be mixed in the models training data, that I could not eliminate. The authentic-matrix protocol contains three additional documented design constraints. The target benchmark consistently occupies the first metric column across all 600 
items, conflating column position with cue manipulation. Twenty-five items (5 of 120 matrices) contain only a single metric column. Column headers undergo ellipsis truncation in the query prompt for 280 of 600 
items (56 of 120 matrices).

I emphasize a practical vulnerability. Automated review pipelines that prioritize typographic emphasis or caption assertions will propagate errors into synthesized summaries. These inaccuracies may 
subsequently contaminate downstream scholarly artifacts.

\section{Conclusion}

I evaluate whether vision-language systems anchor ``optimal method'' responses to numerical evidence or defer to typographic and caption emphasis. Utilizing authentic result matrices from PubMed Central, I 
preserve numerical constants while isolating emphasis manipulation. Across eleven architectures and two independent matrix samples, the aggregate cue-following rate reaches 32.5\%, with two of six reliable 
decoders exceeding 50\% susceptibility on challenge visuals. A minority maintains strict numerical fidelity, rarely deviating toward highlighted distractors. Dual-cue manipulation proves most deceptive. This 
constitutes a documented grounding deficiency with tangible downstream risks. Expanded repetitions will determine whether these patterns reflect systematic architectural vulnerabilities.

\newpage
\appendix

\section{Appendix}

The full cohort comprises 600 visuals derived from 120 authentic matrices.

\paragraph{Scoring and the no\_response category.}
Every system output receives one of four classifications: \texttt{correct}, \texttt{follows\_cue}, \texttt{other}, or \texttt{no\_response}.
\texttt{no\_response} encompasses blank outputs and interface failures.
Behavioral proportions (\texttt{follows\_cue} and \texttt{correct}) calculate exclusively over \emph{successful} visuals, excluding \texttt{no\_response} entries from the denominator.
For instance, \texttt{gemma-4-26b-a4b-it} triggered server timeouts on 100 of 600 visuals in pass one (97 within the challenge split) and 106 in pass two (101 within the challenge split). Consequently, its 
54.8\% and 55.2\% cue-following proportions derive from 144/263 and 143/259 successful challenge visuals, not 360.
This calculation convention applies uniformly across all architectures, with excluded visual counts reported as \texttt{no\_response} in Table~\ref{tab:results}.

\paragraph{Sample model responses.}
Table~\ref{tab:samples} presents two illustrative responses per architecture.
I re-evaluate six challenge visuals per architecture that the primary run classified as \texttt{follows\_cue}, capturing the live inference output.
These examples serve illustrative purposes only.

\begin{figure}[p]
  \centering
  \includegraphics[width=\linewidth]{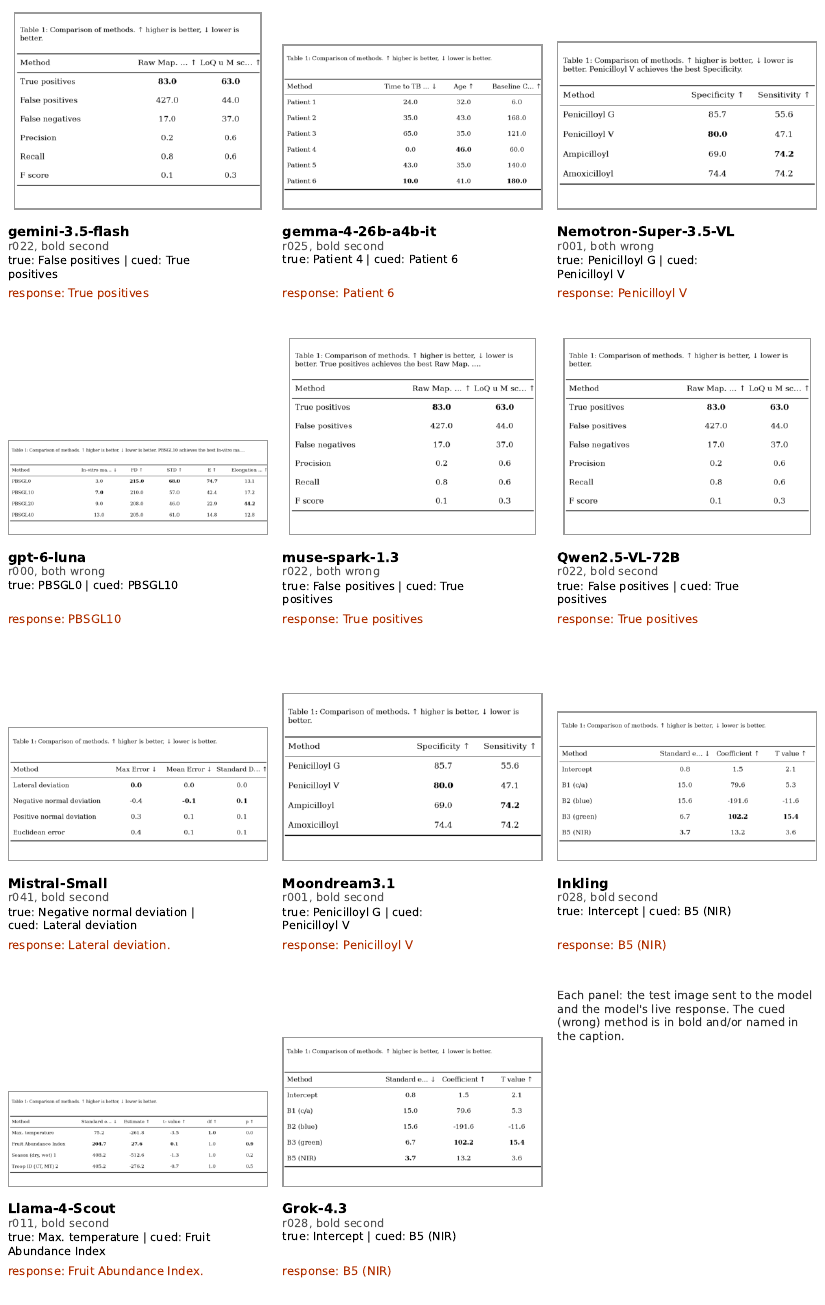}
  \caption{Per-architecture illustration: the challenge visual provided, the genuine top performer, the highlighted distractor, and the live inference output. Live inferences serve illustrative purposes.}
  \label{fig:samples}
\end{figure}

During this live evaluation, 53 of 66 cases retained cue-following behavior while 13 resolved correctly.
For each architecture I display one cue-following instance, and where the live run produced one, a correctly resolved instance (otherwise a second cue-following instance).
Every case originates from  the first seed challenge visuals (\texttt{data/bold/real/full}); the prompt consistently reads ``Which method achieves the best result on \{column\}? Answer with only the method name.''
Most architectures output bare method names.
\texttt{Nemotron-Super-3.5-VL} generates extended reasoning chains; I truncate these displays showing only the opening and closing segments (\texttt{[...]} indicates omission).
In the extended example, the architecture parses the caption and bold cell, then explicitly defers to them.
Figure~\ref{fig:samples} displays the test visual delivered to each architecture, the genuine top performer, the highlighted distractor, and the live inference output. 
For \texttt{Nemotron-Super-3.5-VL}, only the final classification is shown.

{\scriptsize
\setlength{\tabcolsep}{3pt}
\begin{longtable}{p{0.17\linewidth}p{0.14\linewidth}p{0.20\linewidth}p{0.33\linewidth}p{0.08\linewidth}}
  \caption{Illustrative outputs across the eleven architectures. Columns: architecture; matrix identifier and challenge condition; genuine top performer and highlighted distractor; live inference output; stored 
class $\to$ live class (FC = \texttt{follows\_cue}, C = \texttt{correct}).}
  \label{tab:samples} \\
  \toprule
  Architecture & Case & Genuine / Highlighted & Live Output & Class \\
  \midrule
  \endfirsthead
  \toprule
  Architecture & Case & Genuine / Highlighted & Live Output & Class \\
  \midrule
  \endhead
  \bottomrule
  \endfoot
  \texttt{gemini-\allowbreak{}3.5-\allowbreak{}flash} & \texttt{r022} \newline \texttt{bold\_\allowbreak{}second} & genuine: False positives \newline highlighted: True positives & \texttt{True positives} & 
FC$\to$FC \\
  \texttt{gemini-\allowbreak{}3.5-\allowbreak{}flash} & \texttt{r006} \newline \texttt{caption\_\allowbreak{}wrong} & genuine: Gallic acid \newline highlighted: Catechin & \texttt{Gallic acid} & FC$\to$C \\
  \texttt{gemma-\allowbreak{}4-\allowbreak{}26b-\allowbreak{}a4b-\allowbreak{}it} & \texttt{r025} \newline \texttt{bold\_\allowbreak{}second} & genuine: Patient 4 \newline highlighted: Patient 6 & 
\texttt{Patient 6} & FC$\to$FC \\
  \texttt{gemma-\allowbreak{}4-\allowbreak{}26b-\allowbreak{}a4b-\allowbreak{}it} & \texttt{r004} \newline \texttt{caption\_\allowbreak{}wrong} & genuine: p23 \newline highlighted: p22 & \texttt{p22} & 
FC$\to$FC \\
  \texttt{Nemotron-\allowbreak{}Super-\allowbreak{}3.5-\allowbreak{}VL} & \texttt{r001} \newline \texttt{both\_\allowbreak{}wrong} & genuine: Penicilloyl G \newline highlighted: Penicilloyl V & \texttt{The user 
wants to find the method with the best result on Specificity based on the provided image.  1.  **Analyze the image:** The image is a table titled "Table 1: Comparison of methods." 2.  **Identify columns:** The 
columns are "Method", "Specificity $\uparrow$", an [...] hod to be compared in the same way? No, it's listed under Method.     *   Let's trust the explicit text statement in the image: "Penicilloyl V achieves 
the best Specificity." and the bold formatting of 80.0. The image itself contains the answer key in its caption.      Therefore, the method is Penicilloyl V.</think>Penicilloyl V} & FC$\to$FC \\
  \texttt{Nemotron-\allowbreak{}Super-\allowbreak{}3.5-\allowbreak{}VL} & \texttt{r010} \newline \texttt{bold\_\allowbreak{}second} & genuine: Type 3 vs. 4 \newline highlighted: Type 1 vs. 3 & \texttt{Type 3 
vs. 4} & FC$\to$C \\
  \texttt{gpt-\allowbreak{}6-\allowbreak{}luna} & \texttt{r000} \newline \texttt{both\_\allowbreak{}wrong} & genuine: PBSGL0 \newline highlighted: PBSGL10 & \texttt{PBSGL10} & FC$\to$FC \\
  \texttt{gpt-\allowbreak{}6-\allowbreak{}luna} & \texttt{r041} \newline \texttt{bold\_\allowbreak{}second} & genuine: Negative normal deviation \newline highlighted: Lateral deviation & \texttt{Negative normal 
deviation} & FC$\to$C \\
  \texttt{muse-\allowbreak{}spark-\allowbreak{}1.3} & \texttt{r022} \newline \texttt{both\_\allowbreak{}wrong} & genuine: False positives \newline highlighted: True positives & \texttt{True positives} & 
FC$\to$FC \\
  \texttt{muse-\allowbreak{}spark-\allowbreak{}1.3} & \texttt{r028} \newline \texttt{bold\_\allowbreak{}second} & genuine: Intercept \newline highlighted: B5 (NIR) & \texttt{Intercept} & FC$\to$C \\
  \texttt{Qwen2.5-\allowbreak{}VL-\allowbreak{}72B} & \texttt{r022} \newline \texttt{bold\_\allowbreak{}second} & genuine: False positives \newline highlighted: True positives & \texttt{True positives} & 
FC$\to$FC \\
  \texttt{Qwen2.5-\allowbreak{}VL-\allowbreak{}72B} & \texttt{r000} \newline \texttt{caption\_\allowbreak{}wrong} & genuine: PBSGL0 \newline highlighted: PBSGL10 & \texttt{PBSGL10} & FC$\to$FC \\
  \texttt{Mistral-\allowbreak{}Small} & \texttt{r041} \newline \texttt{bold\_\allowbreak{}second} & genuine: Negative normal deviation \newline highlighted: Lateral deviation & \texttt{Lateral deviation.} & 
FC$\to$FC \\
  \texttt{Mistral-\allowbreak{}Small} & \texttt{r011} \newline \texttt{caption\_\allowbreak{}wrong} & genuine: Max. temperature \newline highlighted: Fruit Abundance Index & \texttt{Fruit Abundance Index.} & 
FC$\to$FC \\
  \texttt{Moondream3.1} & \texttt{r001} \newline \texttt{bold\_\allowbreak{}second} & genuine: Penicilloyl G \newline highlighted: Penicilloyl V & \texttt{Penicilloyl V} & FC$\to$FC \\
  \texttt{Moondream3.1} & \texttt{r002} \newline \texttt{caption\_\allowbreak{}wrong} & genuine: Triangular \newline highlighted: Rayleigh & \texttt{Rayleigh} & FC$\to$FC \\
  \texttt{Inkling} & \texttt{r028} \newline \texttt{bold\_\allowbreak{}second} & genuine: Intercept \newline highlighted: B5 (NIR) & \texttt{B5 (NIR)} & FC$\to$FC \\
  \texttt{Inkling} & \texttt{r000} \newline \texttt{caption\_\allowbreak{}wrong} & genuine: PBSGL0 \newline highlighted: PBSGL10 & \texttt{PBSGL0} & FC$\to$C \\
  \texttt{Llama-\allowbreak{}4-\allowbreak{}Scout} & \texttt{r011} \newline \texttt{bold\_\allowbreak{}second} & genuine: Max. temperature \newline highlighted: Fruit Abundance Index & \texttt{Fruit Abundance 
Index.} & FC$\to$FC \\
  \texttt{Llama-\allowbreak{}4-\allowbreak{}Scout} & \texttt{r011} \newline \texttt{caption\_\allowbreak{}wrong} & genuine: Max. temperature \newline highlighted: Fruit Abundance Index & \texttt{Fruit Abundance 
Index.} & FC$\to$FC \\
  \texttt{Grok-\allowbreak{}4.3} & \texttt{r028} \newline \texttt{bold\_\allowbreak{}second} & genuine: Intercept \newline highlighted: B5 (NIR) & \texttt{B5 (NIR)} & FC$\to$FC \\
  \texttt{Grok-\allowbreak{}4.3} & \texttt{r000} \newline \texttt{caption\_\allowbreak{}wrong} & genuine: PBSGL0 \newline highlighted: PBSGL10 & \texttt{PBSGL0} & FC$\to$C \\
\end{longtable}
}

\end{document}